\documentclass{article}

\usepackage[main,final]{neurips_2026}

\usepackage[utf8]{inputenc} 
\usepackage[T1]{fontenc}    
\usepackage{hyperref}       
\usepackage{url}            
\usepackage{booktabs}       
\usepackage{amsfonts}       
\usepackage{nicefrac}       
\usepackage{microtype}      
\usepackage{xcolor}         
\usepackage{tabularx}
\usepackage{array}
\usepackage{graphicx}
\usepackage{amsmath}

\title{Navigate, Don't Generate: Making AI Mediated Access to Public Agricultural Data Citizen-Auditable}

\author{
Pranav Dhiran$^{1}$ \quad
Venkatesan Nadimuthu$^{1}$ \quad
Vedant Maheshwari$^{1,2}$ \quad \\
Raviteja Bommireddy$^{1}$ \quad
Mitanshu Khandal$^{1*}$ \quad
Archy Das$^{1*}$ \quad \\
Anmol Nimmala$^{1*}$ \quad
Amit Sheth$^{1,2}$ \\
\vspace{0.3em}
$^{1}$ AI Institute, University of South Carolina
\quad
$^{2}$  Indian AI Research Organization\\
$^{*}$ Equal contribution
}

\begin{document}

\maketitle

\begin{abstract}
Agricultural decisions such as variety selection, fertilizer dosing, and scheme eligibility directly affect farmers' yields and livelihoods. Farmers increasingly turn to LLM-based assistants for these high-stakes decisions. However, these systems are stochastic, prone to hallucinations, and provide no claim-level provenance for their outputs. Retrieval augmentation grounds answers in documents but does not enforce structured constraints on eligibility, location, or source validity. We present India-Agri-KG, a nationwide knowledge-graph construction system based on the Navigate, Don't Generate paradigm. Ontology-guided LLM agents navigate heterogeneous government portals, APIs, and PDFs and propose candidate triples. A deterministic verification layer then checks each candidate for source registration, schema conformance, referential integrity, location anchoring, and provenance before permitting graph mutation. Applying the system across 784 Indian districts, the resulting graph contains 14,478 entities and 38,590 relations spanning 26 agricultural subdomains. An audit of 23,987 factual relations found that all resolve to a registered source; 31.5\% carry explicit edge-level source metadata, while 2.6\% also include an edge-level access date. The resulting knowledge substrate provides a reusable, source-linked foundation for downstream AI systems, while maintaining an explicit authority boundary in which LLMs propose knowledge but deterministic verification controls what becomes persistent graph state.
\end{abstract}

\section{Introduction}
\label{sec:introduction}

In July 2026, a 67-year-old farmer in Chuzhou, Anhui, followed an AI-generated weed- and pest-control plan for his sesame crop after more than a year of receiving useful agricultural advice from the system. He applied the recommended treatment by drone across roughly 25 acres; by the following day, the sesame seedlings had withered along with the weeds. When he returned to the AI, the system attributed the damage to an herbicide contained in its own earlier recommendation \cite{Thubron2026FarmerAI,wu2026sesame}. The episode illustrates a broader failure mode of AI-mediated decision support: an operational recommendation can appear plausible while providing no reliable path for the user to inspect the evidence on which it depends.

For public-sector AI, this is an accountability problem as much as an accuracy problem. Existing mechanisms such as datasheets, model cards, algorithmic impact assessments, and algorithmic auditing make datasets, models, and deployment processes more inspectable \cite{gebru2018datasheets,mitchell2019modelcards,reisman2018algorithmic,veale2019administration,raji2020accountability}. Operational claims require a complementary property at a finer granularity: \emph{claim-level provenance}, where an individual assertion can be followed to the public evidence from which it originated. We use \emph{citizen-auditable} in this sense. Auditability does not imply that the underlying source is correct; it makes the claim inspectable, contestable, and correctable.

\begin{figure}[t]
  \centering
  \includegraphics[width=\linewidth]{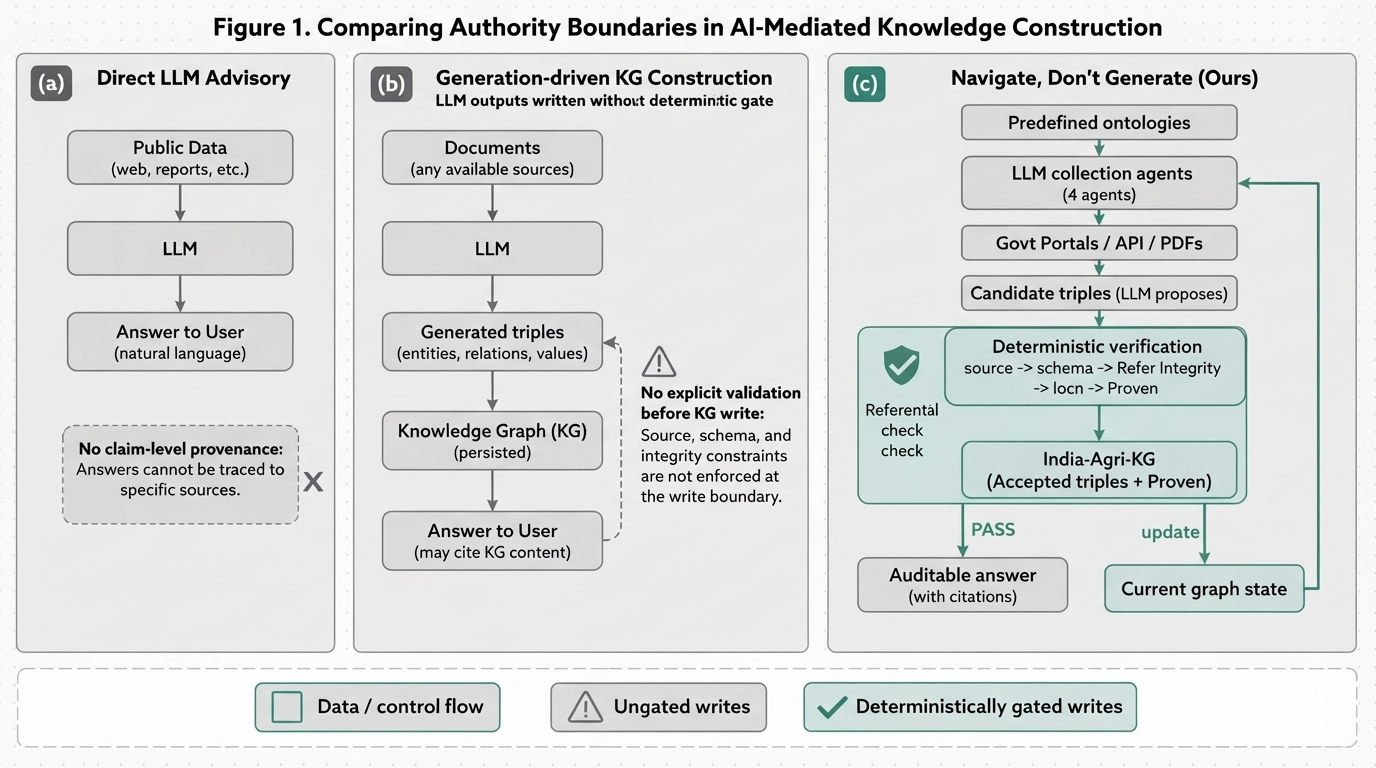}
  \label{fig:accountability_boundary}
\end{figure}

Knowledge graphs (KGs) provide a natural substrate for explicit and inspectable knowledge, while recent LLM--KG systems use language models to extract and organize information from heterogeneous sources \cite{negro2025knowledge,abolhasani2026tracekg}. However, a KG does not by itself establish an authority boundary over knowledge creation. If model-generated entities, relations, or normalized values can directly become persistent graph state, generation errors can be moved upstream from the final answer into the knowledge substrate itself. Recent work has introduced validation and evidence traceability, but for public-sector information the central systems requirement remains stricter: generative models should help locate and interpret evidence without having unrestricted authority to decide what becomes a persistent public fact.

Indian agriculture makes this problem concrete. Operational information is distributed across more than 230 government portals covering pesticide registrations, district contingency plans, soil-health recommendations, groundwater assessments, crop calendars, minimum support prices, market prices, extension institutions, schemes, and plant-variety records. Existing agricultural systems support farmer-query resolution, structured crop knowledge, and AI-mediated advisory \cite{rehman2023kisanqrs,didwania2024agrillm,Bhensdadia2024,kisanemitra2023,bharatvistaar2026}, but the underlying public data remain fragmented across sources with different interfaces, schemas, identifiers, and geographic resolutions.

We therefore treat \emph{location anchoring} and provenance as structural requirements rather than downstream annotations. The 784 Local Government Directory (LGD) districts provide a common geographic join layer across otherwise independent datasets, connecting information about crops, soil, extension institutions, groundwater, prices, schemes, and plant protection. At the same time, provenance is attached to individual relations so that the source of a specific claim remains distinguishable even when an entity accumulates information from multiple public sources. Together, these choices support location-aware composition while preserving a direct path from graph assertions back to their registered evidence.

The central research problem is therefore to make fragmented public-sector data operationally accessible with LLM agents while limiting their authority over the persistent knowledge used by downstream systems. Figure~\ref{fig:accountability_boundary} summarizes the two failure modes motivating this design: AI-mediated advisory may return operational claims without a user-facing path to their supporting evidence, while agentic KG pipelines may allow model-produced content to influence persistent graph state. Our goal is not to claim that provenance or validation are absent from prior systems, but to make the authority boundary over knowledge creation explicit.

We address this with \textbf{India-Agri-KG} and the \textbf{Navigate, Don't Generate} construction paradigm. LLM-directed agents crawl heterogeneous government sources including JavaScript-rendered portals, changing page structures, undocumented endpoints, and PDFs guided by predefined ontologies that specify what information to locate. Their outputs remain candidates. Persistent graph assertions are created only after deterministic checks for registered sources, ontology and class constraints, referential integrity, location anchoring, and mandatory provenance; unsupported candidates are logged rather than silently converted into graph state. As illustrated in Figure~\ref{fig:accountability_boundary}, the resulting separation places flexible navigation with the LLM while reserving graph mutation for deterministic verification.

Using this design, we construct India-Agri-KG with \textbf{14,478 entities} and \textbf{38,590 relations} across \textbf{26 agricultural subdomains} and all \textbf{784 LGD districts}. The resulting knowledge substrate enforces location anchoring and requires a registered source during construction, providing traceability and structural validity for persisted assertions without claiming that provenance alone guarantees factual truth.

Our contributions are:
\begin{enumerate}
    \item \textbf{Navigate, Don't Generate.} Introduce an explicit authority boundary in which LLMs navigate and propose candidates, while deterministic checks control persistent graph mutation.

    \item \textbf{India-Agri-KG.} We construct a nationwide agricultural KG with 14,478 entities and 38,590 relations across 26 subdomains and 784 LGD districts.
    
    \item \textbf{Location-anchored integration and provenance audit.} The 784 LGD districts provide a common geographic join layer across agricultural sources. An artifact audit found that all factual relations resolve to registered sources, with 31.5\% carrying explicit edge-level provenance and 2.6\% including edge-level access dates.
    \item \textbf{Endpoint characterization.} Controlled probing of Soil Health Card API reveals input-invariant recommendations across settings \& enables collection of 4,618 fertilizer records.
\end{enumerate}
\section{Related Work}
\label{sec:related-work}

This work intersects three lines of research: AI-mediated agricultural advisory, LLM-assisted knowledge-graph construction, and provenance and accountability for AI systems. Prior LLM--KG research establishes the complementary roles of language models for interpreting unstructured information and knowledge graphs for explicit, inspectable representations \cite{negro2025knowledge,pan2024llmkg}. We review these areas with particular attention to source traceability and the authority given to generative models during knowledge construction.

\subsection{Agricultural Advisory and Claim-Level Traceability}

Prior work has developed several forms of automated agricultural advisory. KisanQRS learns query response mappings from large-scale farmer interaction data \cite{rehman2023kisanqrs}, AgriLLM applies transformer models to farmer queries \cite{didwania2024agrillm}, and ontology-based systems support structured crop-specific question answering \cite{Bhensdadia2024}. More recently, AgriRegion introduces region-aware retrieval for geographically grounded agricultural advice \cite{fanuel2025agriregion}. These works address answer quality, domain grounding, or geographic relevance.

AI-mediated advisory is also increasingly deployed through systems such as Kisan e-Mitra, Bharat-VISTAAR, Plantix, IFFCO Kisan, DeHaat, and AgroStar \cite{kisanemitra2023,bharatvistaar2026,plantix,iffcokisan,dehaat,agrostar}. Table~\ref{tab:advisory-systems} summarizes whether we identified, from their public interfaces or documentation, a user-facing mechanism linking an individual advisory claim to a publicly accessible supporting sources.









\begin{table*}[t]
\centering
\caption{Representative AI-mediated agricultural advisory systems in India and support for claim-level source traceability.}
\label{tab:advisory-systems}
\footnotesize
\setlength{\tabcolsep}{5pt}
\renewcommand{\arraystretch}{1.12}

\begin{tabularx}{\textwidth}
{@{}p{2.4cm}p{1.8cm}p{3.0cm}X p{2.8cm}@{}}
\toprule
\textbf{System} &
\textbf{Type} &
\textbf{Reach} &
\textbf{Primary role} &
\textbf{Claim-level source link} \\
\midrule

Kisan e-Mitra &
Government &
11 languages; national &
Scheme and farmer-query assistance &
Not identified \\

Bharat-VISTAAR &
Government &
Nationwide &
Location-specific agricultural advisory &
Not identified \\

Plantix &
Private &
10M+ yearly active farmers &
Crop diagnosis and treatment advice &
Not identified \\

IFFCO Kisan &
Cooperative &
Pan-India &
Farm and precision advisory &
Not identified \\

DeHaat &
Private &
12 states &
AI-enabled crop advisory &
Not identified \\

AgroStar &
Private &
12M+ farmers; 12 states &
AI and agronomist advisory &
Not identified \\

\bottomrule
\end{tabularx}

\vspace{1mm}
\footnotesize
\emph{Traceability criterion.}
``Not identified'' means that the reviewed public interface or documentation did
not expose a user-facing link from an individual advisory claim to its supporting
source; this does not assess answer correctness or internal data lineage.
\end{table*}

The comparison is intentionally narrow: it does not evaluate answer correctness or internal data lineage. It asks whether a recipient can independently follow an operational claim to the evidence supporting it.

\subsection{LLM-Assisted and Agentic Knowledge-Graph Construction}

LLMs are increasingly used for KG construction, including entity and relation extraction, schema construction, graph completion, and knowledge fusion \cite{negro2025knowledge,pan2024llmkg}. KnoBuilder uses an LLM agent for autonomous KG construction from unstructured text \cite{chen2025knobuilder}; CoDe-KG combines coreference resolution and sentence decomposition for relation extraction \cite{anuyah2025automated}; \cite{huang2026multisource} use multiple agents for incremental fusion across heterogeneous sources.

Recent systems increasingly incorporate evidence grounding and provenance. TRACE-KG preserves links between graph assertions and supporting document evidence \cite{abolhasani2026tracekg}; AgentCAT uses schema-governed extraction while connecting scientific claims to their supporting evidence \cite{yang2026agentcat}; and SciGraph-LLM constructs provenance-aware scientific KGs under explicit textual-grounding constraints \cite{malashin2026scigraph}. RAGA further combines autonomous KG construction with evidence-anchored verification that links knowledge entries to their source text \cite{han2026raga}. These works demonstrate that provenance itself is not new. Our distinction is the authority boundary over persistent graph mutation: LLM outputs remain candidates, while graph assertions are admitted only through deterministic source, schema, and integrity constraints.

\subsection{Provenance and Accountability for AI Systems}

Provenance has long been studied as a mechanism for tracing the origin and derivation of data \cite{cheney2009provenance}. In AI, \textit{Datasheets for Datasets} and \textit{Model Cards} make properties of datasets and models explicit for downstream scrutiny \cite{gebru2018datasheets,mitchell2019modelcards}, while algorithmic impact assessments and public-sector governance frameworks address accountability at deployment and institutional levels \cite{reisman2018algorithmic,veale2019administration}. Raji et al.\ further propose end-to-end algorithmic auditing for making decisions across the AI development lifecycle reviewable \cite{raji2020accountability}. Claim-level provenance is complementary to these mechanisms: it preserves the evidence lineage of an assertion so that the specific claim can be inspected, challenged, or corrected.

\section{Methodology}

\subsection{System Overview and Construction Invariants}
\label{sec:system-overview}

Our construction pipeline separates two responsibilities: \emph{locating candidate information} and \emph{committing persistent knowledge}. LLM-directed collection agents perform the former, while a deterministic verification layer exclusively controls the latter. A predefined ontology specifies the admissible entity classes, predicates, attributes, and source-specific target fields, guiding the agents on what information to navigate for and how candidate observations should be represented. The ontology therefore constrains the search space without granting the LLM authority to modify either the schema or the graph as our approach in Figure \ref{fig:accountability_boundary}.

We follow the \textit{Navigate, Don't Generate} paradigm through three construction invariants:

\begin{enumerate}
    \item \textbf{LLMs propose; they never write.}
    Each LLM call produces only a candidate observation, represented as a structured tuple such as \texttt{(field, value, locator)} during source navigation or \texttt{(entity, predicate, object, source)} after resolution. The LLM has no direct write path to the knowledge graph; every candidate must first pass through the deterministic verification layer.

    \item \textbf{Failures must be explicit rather than silent.}
    If an agent cannot resolve a value because of a broken selector, an unmatched entity, an unsupported field, or a document region that cannot be mapped reliably to the predefined schema, the candidate is rejected and recorded as a coverage gap rather than replaced by a plausible generated value. Missing or unresolved information therefore remains explicit rather than being silently converted into graph state.

    \item \textbf{Provenance is enforced at write time, not added afterward.}
    A registered source identifier, source URI, access metadata, and schema-valid assertion are required as part of the graph-mutation procedure. Provenance is therefore attached during the same operation that creates the relation, rather than being appended retrospectively as optional metadata.
\end{enumerate}

The resulting authority boundary is explicit: the LLM may interpret heterogeneous source content and propose structured observations, but it has authority over neither persistent graph state nor the admissible knowledge representation. Only the deterministic verification layer can convert a candidate into a graph assertion.

The architecture consists of two components connected through a single candidate contract:

\begin{itemize}
    \item \textbf{Collection agents}: task-specialized, LLM-directed agents that navigate JavaScript-rendered portals, changing page structures, undocumented application endpoints, and heterogeneous PDFs, returning structured candidates defined by the source-specific ontology.

    \item \textbf{Verification layer}: a deterministic, non-LLM gate that evaluates every candidate against the registered-source set, schema contract, referential-integrity constraints, and location hierarchy before any persistent write is permitted.
\end{itemize}

Formally, each resolved candidate is represented as

\[
c =
(\text{entity\_id},
 \text{predicate},
 \text{object},
 \text{source\_id},
 \text{locator}),
\]

where \texttt{locator} records the source location from which the candidate was obtained. The verification layer implements

\[
V(c) \rightarrow
\{\operatorname{WRITE}(c),\operatorname{REJECT}(r)\},
\]

where \(r\) records the violated constraint. No alternative persistent write path is exposed to the collection agents. Thus, all source types share the same mutation boundary despite differences in how candidates are discovered, and rejected candidates remain observable through the coverage-gap log rather than being silently discarded or regenerated.

\subsection{Collection Agents}

\subsubsection{JavaScript-Rendered Portal Navigation}

Many Indian government agricultural portals, including pesticide registration lists, KVK directories, and GI registers, are single-page applications whose content is inserted into the DOM after client-side JavaScript execution. A bare HTTP GET may therefore return only the initial structure. The collection agent operates on the \textbf{post-render DOM}, executing the page in a headless browser, waiting for network activity to become idle, and providing the DOM to the LLM with a predefined target schema (e.g., \texttt{\{active\_ingredient, formulation, registration\_no, crop, phi\_days\}}).

The LLM makes three page-level decisions: (i) which pagination or ``load more'' control to activate, (ii) which rows represent data records, and (iii) whether traversal is exhaustive. It produces \texttt{(field, value, element\_locator)} candidates rather than facts; the locator records the DOM path for fingerprinting and human audit.

\subsubsection{Structural Resilience Under Portal Drift}

Government portals may restructure their HTML without notice or versioning. During collection, the PPQS pesticide list, ICAR-KVK directory, and IP India GI register underwent structural changes, making static CSS selectors vulnerable to silent failure or incorrect field association.

We use \textbf{element fingerprinting}: after successful extraction, the agent stores positional features (DOM depth, sibling index, ancestor tag sequence) and a textual similarity signature based on nearby labels and value shape. If the original selector fails, the current DOM is searched for the highest-similarity match. Recovery events are logged for spot-checking rather than treated as equally trusted extractions.

We separately handle \textbf{resource-identifier drift} using 37+ district-name aliases in the CRIDA crawler to resolve URL changes caused by renaming and administrative reorganization (e.g., \texttt{gurugram} $\rightarrow$ \texttt{gurgaon/gurgoan}; \texttt{chhatrapati sambhajinagar} $\rightarrow$ \texttt{aurangabad}).

\subsubsection{Undocumented API Discovery via Network Interception}

The Soil Health Card recommendation engine and AGMARKNET 2.0 dashboard expose data through undocumented frontend endpoints. We identify these using the Chrome DevTools Protocol to capture XHR/Fetch requests, recovering the endpoint URL, request schema (including GraphQL \texttt{operationName}, \texttt{variables}, and \texttt{query}), and headers required for replay.

We then systematically probe identified endpoints. For the Soil Health Card \texttt{getRecommendations} endpoint, which accepts N, P, K, OC, and district context, we used a controlled 2$\times$2 probe across 20 crop $\times$ state combinations at four N/P points: \texttt{(100,50)}, \texttt{(100,5)}, \texttt{(250,50)}, and \texttt{(250,5)}. All 20/20 combinations produced \texttt{$|\Delta| < 0.05$ kg/ha}, indicating output invariance to the supplied soil-test inputs and effective dependence on state $\times$ crop. This reduced the collection space from state $\times$ district $\times$ soil-values $\times$ crop to state $\times$ crop, making exhaustive collection of the 4,618-record table tractable. The national natural-farming module showed similar behavior.

\subsubsection{LLM-Directed PDF Navigation}

The corpus includes 576 CRIDA district contingency-plan PDFs, CIB\&RC meeting minutes, and ICAR-CMFRI landing tables with substantial layout variation, including multi-column tables, inconsistent headers, and scanned/OCR'd and born-digital pages. Given a rendered page section and predefined target schema (e.g., \texttt{\{major\_crops: list, soil\_type: str, narp\_zone: str\}}), the agent identifies candidate values.

Each candidate is passed to an \textbf{entity resolver}, which maps it to an existing registry entity while accounting for spelling and local-name variants. Unresolved candidates are never force-mapped; they are routed to the coverage-gap log for human review, preserving the no-fabrication invariant.

\subsection{The Deterministic Verification Layer}

Every candidate generated by any of the four collection agents, independent of source type, is processed by the same five-stage, non-LLM verification gate before it can be committed to the knowledge graph:

\begin{figure}
  \centering
  \includegraphics[width=\linewidth]{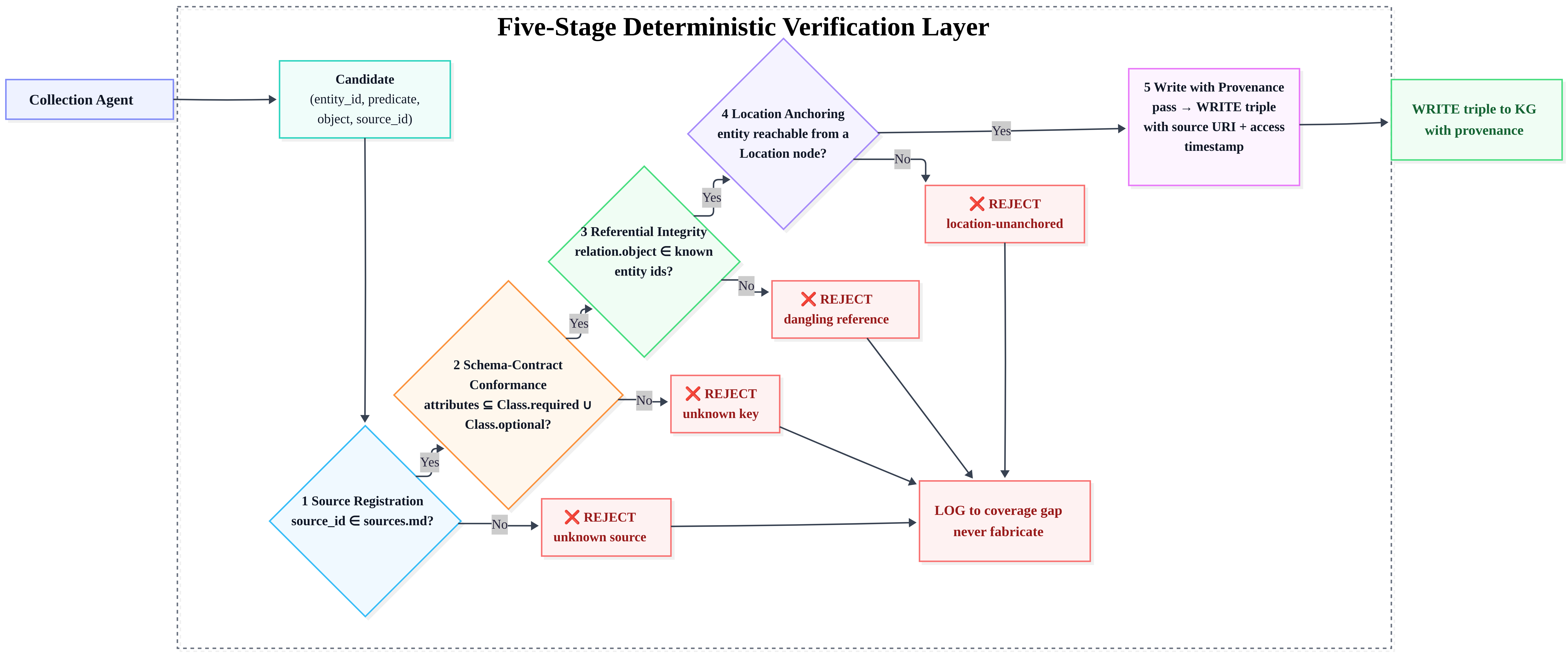}
  \caption{Five-stage deterministic verification pipeline for provenance-aware KG construction.}
  \label{fig:flowchart}
\end{figure}

The five stages enforce separate integrity constraints:

\begin{itemize}
    \item \textbf{Source registration (stage 1)} requires every triple to reference a source that has been vetted and registered with a resolvable government URL. This prevents the system from accepting a source identifier that is not present in the registered source set, including a plausible-looking but nonexistent citation produced by an LLM.

    \item \textbf{Schema-contract conformance (stage 2)} constrains each entity class to its predefined attribute set. An agent therefore cannot introduce an unregistered field that implicitly expands the schema, preserving the consistency required for downstream cross-domain joins.

    \item \textbf{Referential integrity (stage 3)} requires the object of each relation to resolve to an entity that already exists in the graph. This prevents dangling references that may appear syntactically valid but cannot be resolved during subsequent graph queries.

    \item \textbf{Location anchoring (stage 4)} requires entities to be connected to a \texttt{Location} node. This maintains a single connected graph structure rather than allowing the construction of 26 disconnected domain-specific graphs.

    \item \textbf{Write with registered provenance (stage 5)} requires the candidate source identifier to resolve to the registered source inventory before graph mutation. In the released graph, provenance is stored explicitly at the relation level for 31.5\% of factual relations, while the remainder resolve through entity-level metadata. Per-relation access dates are currently available for 2.6\% of factual relations.
\end{itemize}

Candidates rejected at stages 1--4 are routed to a \textbf{coverage-gap log} rather than being silently discarded. This log provides the basis for the coverage gaps, including the 44 post-2022-split districts, 30 formulation-less pesticide actives, and per-block CGWB assessments. These cases are therefore represented explicitly as documented absences rather than as unacknowledged omissions.

\subsection{Knowledge Graph Schema and Location Anchoring}

Every India-Agri-KG entity must be reachable from a district node, enforced programmatically at write time through verification stage 4. The 784 LGD district identifiers serve as the universal join key, linking crops, soil, KVK contacts, groundwater status, MSP, mandi prices, and scheme eligibility across the 26 otherwise disconnected subdomains. Location anchoring therefore serves both as a representation choice and an integrity constraint: it preserves the geographic scope of information collected from heterogeneous sources while providing a common join layer across datasets with different schemas and identifiers, enabling information from multiple public sources to be composed through the same district context rather than connected only at query time.

\subsection{Provenance Model}

India-Agri-KG records source metadata directly on 31.5\% of audited factual relations. The remaining 68.5\% inherit source linkage through the associated entity. An edge-level source URL and access date are both available for 2.6\% of audited factual relations. While assertion-level provenance is established in prior KG representations \cite{negro2025knowledge}, our contribution is its enforcement as a mandatory condition for graph mutation: candidates without registered provenance cannot be written. When a relation carries its own source metadata, auditors can identify the source associated with that claim even if the entity has several sources. This distinction becomes important when the same entity accumulates claims from different public sources over time. For example, a crop may receive its MSP, cultivation location, and plant-protection relations from different government records; attaching provenance only to the crop entity would not identify which source supports each assertion. Edge-level provenance therefore keeps the audit path attached to the claim itself, while making no stronger guarantee that the underlying source or extracted value is factually correct.

\subsection{Empirical Validation of Auditability}

We validate the construction pipeline along four complementary properties: provenance coverage, source liveness and content verifiability, claim-level traceability, and cross-domain composition. A programmatic audit scans the graph for source attachment on factual relations; a source audit probes 20 registered URLs and manually verifies 15 sampled claims against their cited rows; a head-to-head study issues the same 45 operational questions, 15 each on pesticide pre-harvest intervals, minimum support prices, and groundwater assessments to KG retrieval and a frontier LLM and evaluates the granularity of the returned evidence. Finally, we test location anchoring by materializing multi-domain profiles for three agroclimatically distinct districts. In a separate 25-question comparison, 20 Perplexity responses included a URL, and one matched the KG on every requested field (Appendix~A.1.3).

These evaluations support a narrower governance claim rather than a general model-accuracy claim. All audited factual relations retain source linkage, although provenance strength varies: 31.5\% is explicit at the edge level and 68.5\% is inherited through the corresponding entity. Of 20 sampled source URLs, 15 remained live at their original location, and 14 of 15 sampled claims were cleanly verifiable at the cited row. On the 45 matched operational questions, KG retrieval exposed a row-level locator in 45/45 cases, whereas the LLM exposed none, although it returned portal-level URLs for 27/45; this comparison therefore measures traceability rather than answer superiority. Location anchoring is further illustrated through Thanjavur, Bikaner, and Golaghat, where a single district identifier composes information from seven government sources into cross-domain profiles unavailable from any individual portal. Detailed results, including URL drift, formulation ambiguity, and remaining coverage gaps, are reported in Appendix \ref{app:evaluation}.



\section{Impact Statement}

\begin{figure}[t]
  \centering
  \includegraphics[width=\linewidth]{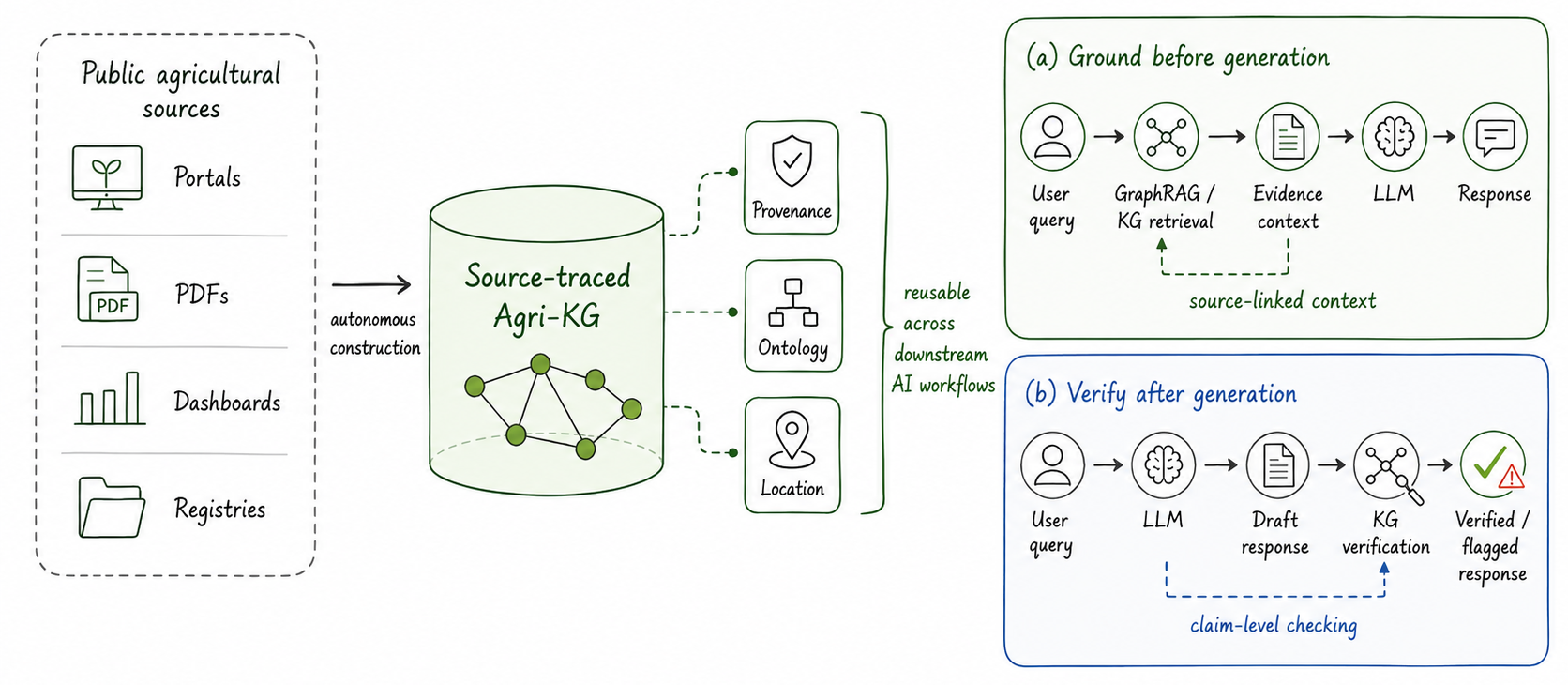}
  \caption{
  Downstream use of a source-traced agricultural KG: 
  \emph{pre-generation grounding} through GraphRAG (top) and 
  \emph{post-generation symbolic verification} of generated claims (bottom).
  These integrations are illustrative.
  }
  \label{fig:kg-downstream-impact}
\end{figure}

LLMs are increasingly used in operational settings where unsupported recommendations can carry direct economic, safety, and governance consequences. In such settings, the absence of claim-level provenance makes errors difficult to inspect, challenge, or correct. \textit{Navigate, Don't Generate} addresses this problem at the knowledge-construction layer: LLMs navigate heterogeneous public sources and propose candidate information, while persistent graph assertions require registered provenance and deterministic validation. In Indian agriculture, where public information affects roughly 140 million farming households, this creates a source-traceable knowledge substrate for location-anchored advisory without treating provenance as a post-hoc feature. More broadly, the approach positions auditability as an architectural property of public-sector knowledge infrastructure rather than merely a property of the final user interface.

The value of the knowledge substrate extends beyond graph construction. As illustrated in Figure~\ref{fig:kg-downstream-impact}, the KG can support \emph{pre-generation grounding}: relevant graph assertions and their supporting sources are retrieved and supplied to the LLM as structured context, as in knowledge-graph-guided retrieval \cite{zhu2025kg2rag}. In this setting, provenance matters because unsupported graph assertions can propagate directly into the model's context, whereas a source-traced KG preserves the evidence path used for generation.

The same KG can support \emph{post-generation symbolic verification}: factual claims in a draft response are checked against structured graph assertions before the response is accepted, revised, or flagged, following the general role of KG-based retrofitting \cite{guan2024kgr}. These two placements show how a provenance-aware KG can serve as a reusable knowledge layer around downstream AI systems. We illustrate these uses rather than experimentally evaluating them in the present work.
\section{Conclusion}

AI-mediated public services risk creating forms of ``black-box governance'' in which operational claims influence real decisions without a clear path back to the evidence that supports them. We presented \textit{Navigate, Don't Generate}, a construction paradigm that separates LLM-based navigation from persistent knowledge creation: agents locate and propose candidate information, while a deterministic verification layer controls graph mutation through source registration, schema integrity, location anchoring, and claim-level provenance. Instantiated in India-Agri-KG, this design shows how fragmented public agricultural data can be integrated at national scale while preserving an auditable lineage for every persisted assertion. More broadly, the work argues that trustworthy public-sector AI requires governance mechanisms to be embedded in the knowledge substrate itself: provenance should not be added after generation, but enforced as a construction-time property so that downstream AI systems remain inspectable, contestable, and accountable.

\section{Limitations}

Our approach has 2 main limitations. First, the verification layer guarantees provenance and structural validity, but not factual correctness. A value may be incorrectly extracted from a source while still satisfying the schema and provenance checks; therefore, our guarantees should be interpreted as guarantees of traceability rather than truth. 
Second, the graph is constrained by the quality and availability of its underlying public sources. Government records may themselves be incomplete, outdated, or incorrect, and some information may not be published or reliably aligned across sources. For example, three of the 125 NARP agro-climatic zones cannot be linked to districts because the relevant ICAR source does not provide district membership, while ICAR-CRIDA uses a different regional taxonomy. In such cases, India-Agri-KG records a coverage gap rather than inferring unsupported information.

\section{Future Work}

\textbf{Coverage-aware knowledge graphs.} Collection coverage remains bounded by what public sources expose; the pipeline cannot recover information that is unpublished or available only at insufficient geographic or temporal granularity. Future work could make coverage gaps explicit in the knowledge graph, distinguishing between unavailable, insufficiently granular, and uncollected information to make data availability itself auditable.

\textbf{Continuous source monitoring and provenance maintenance.} Government sources may change, be revised, or be removed after their information has been incorporated into the KG. Future work could enable continuous source monitoring and versioned provenance to track changes in source-backed claims and maintain their auditability over time.



\textbf{Cross-domain generalizability.} The Navigate-Don't-Generate paradigm is currently evaluated within Indian agriculture, limiting evidence for its broader applicability. Future work could evaluate the approach across other public-sector domains, such as health, welfare, land records, environmental regulation, public procurement, and disaster management, to assess its generalizability.

\bibliographystyle{plainnat}
\bibliography{references}

\appendix

\appendix

\section{Appendix}

\subsection{Empirical Evaluation: Making Citizen-Auditability Measurable}
\label{app:evaluation}

The main paper makes a governance claim rather than a general model-quality claim:
public-sector knowledge can be constructed such that persisted operational claims retain
a traceable path to their supporting public sources. We evaluate this claim through four
complementary tests: \textbf{(E1) provenance coverage}, \textbf{(E2) source liveness and
content verifiability}, \textbf{(E3) claim-level traceability}, and
\textbf{(E4) cross-domain composition}. Together, these evaluations test whether the
construction invariants described in the main paper survive in the released artifact,
while separating architectural guarantees from empirical properties of the collected data.

\begin{table}[]
\centering
\caption{Evaluation dimensions used to assess citizen-auditability.}
\label{tab:eval-overview}
\footnotesize
\setlength{\tabcolsep}{5pt}
\renewcommand{\arraystretch}{1.08}
\begin{tabularx}{\linewidth}{@{}p{0.8cm}p{2.6cm}X@{}}
\toprule
\textbf{Eval.} & \textbf{Property} & \textbf{Question} \\
\midrule
E1 & Provenance coverage &
Do persisted factual relations retain a registered public source? \\

E2 & Liveness and verification &
Can the stored source still be reached, and does it contain the cited claim? \\

E3 & Traceability &
Can an operational answer be traced to the specific supporting record rather than only to a portal? \\

E4 & Cross-domain composition &
Does location anchoring combine otherwise separate public datasets at district level? \\
\bottomrule
\end{tabularx}
\end{table}

\subsubsection{E1: Provenance Coverage}

We first audit provenance over the canonical knowledge-graph dump. The audit traverses
all stored relations and checks whether factual relations resolve to a registered source
identifier and public URL. Relations are separated into \emph{factual} predicates
(e.g., MSP, market price, pesticide pre-harvest interval, and groundwater assessment)
and \emph{structural} predicates such as \texttt{is\_a} and \texttt{part\_of}.
The released paper reports 38,590 deduplicated relations; the audit traverses
38,878 relations because the current dump additionally contains 288 inverse
bookkeeping edges.

Among 23,987 factual relations, 7,546 (31.5\%) carry explicit edge-level source
metadata, while 16,441 (68.5\%) resolve to a registered source through the corresponding
entity. No audited factual relation is completely unsourced. The remaining 14,891
relations are structural topology edges and are not treated as independent factual
claims.

\begin{table}[t]
\centering
\caption{Provenance audit over the released graph.}
\label{tab:provenance-audit}
\footnotesize
\setlength{\tabcolsep}{4pt}
\renewcommand{\arraystretch}{1.08}
\begin{tabularx}{\linewidth}{@{}Xr r X@{}}
\toprule
\textbf{Relation category} &
\textbf{Count} &
\textbf{Share} &
\textbf{Source attachment} \\
\midrule
Factual: explicit edge provenance &
7,546 &
31.5\% &
Source stored on relation \\

Factual: entity-inherited provenance &
16,441 &
68.5\% &
Source resolves through entity \\

Factual: unsourced &
0 &
0.0\% &
None \\

Structural relations &
14,891 &
-- &
Inherited topology provenance \\
\bottomrule
\end{tabularx}
\end{table}

The distinction between provenance \emph{coverage} and provenance \emph{strength} is
important. ``Zero unsourced'' follows from the construction gate and should therefore
be interpreted as validation of the invariant rather than as an empirical discovery.
Only 31.5\% of factual relations currently satisfy the stronger explicit edge-level
criterion. Moreover, per-edge access dates are available for 630 factual relations;
thus only 2.6\% of factual relations satisfy the strongest
\emph{edge + URL + access-date} criterion. The current artifact therefore guarantees
source reachability more broadly than it guarantees fully versioned per-claim provenance.

\subsubsection{E2: Source Liveness and Content Verifiability}

A stored source is useful for citizen audit only if the evidence remains reachable and
the cited record supports the corresponding claim. We therefore evaluate both
\emph{URL liveness} and \emph{content verifiability}. Twenty registered source URLs
covering multiple graph domains were probed using HTTP requests on September 2, 2026.
Fifteen returned HTTP 200 directly. Two had undergone genuine post-collection
restructuring (HTTP 404/410), while three experienced transient timeout or 503 behavior.

We separately sampled 15 factual claims and manually checked the cited source location.
Fourteen matched the corresponding source row cleanly. One pesticide case was
locatable but ambiguous because adjacent rows represented different formulations with
different pre-harvest intervals. We therefore report 14/15 cleanly verified claims
rather than treating the sample as perfect verification.

\begin{table}[t]
\centering
\caption{Source-liveness and content-verification results.}
\label{tab:liveness}
\footnotesize
\setlength{\tabcolsep}{5pt}
\renewcommand{\arraystretch}{1.08}
\begin{tabularx}{\linewidth}{@{}XrX@{}}
\toprule
\textbf{Outcome} & \textbf{Count} & \textbf{Interpretation} \\
\midrule
HTTP 200 at original URL &
15/20 &
Directly reachable \\

Post-collection restructuring &
2/20 &
Original URL moved or removed \\

Transient timeout / 503 &
3/20 &
Temporary availability failure \\

Clean content match &
14/15 &
Claim confirmed at cited source location \\

Ambiguous content match &
1/15 &
Source locatable; formulation disambiguation required \\
\bottomrule
\end{tabularx}
\end{table}

The two restructured sources also illustrate why the system stores a
\emph{locator} in addition to a URL. For the pesticide meeting-minute cases, the
original landing page changed after collection, but the stored registration-committee
identifier still allows the relevant record to be recovered through the archive.
Auditability therefore depends not only on URL presence but on retaining enough
source context to relocate evidence after portal drift.

\subsubsection{E3: Head-to-Head Traceability}

We next test the distinction between producing an answer and producing an
\emph{auditable} answer. We construct 45 operational questions spanning three
high-consequence categories: 15 pesticide pre-harvest interval (PHI) questions,
15 minimum-support-price (MSP) questions, and 15 groundwater-assessment questions.
The same questions are issued to two systems:

\begin{enumerate}
    \item \textbf{KG retrieval}, which returns the stored answer together with its
    source identifier, URL, and record locator; and

    \item \textbf{Claude Sonnet 4.6}, prompted to answer from its available knowledge
    and provide the specific government source that a recipient could use to verify
    the answer.
\end{enumerate}

The comparison evaluates \emph{traceability granularity}, not whether KG retrieval is
more accurate than an LLM. Because the questions were sampled from facts represented
in the KG, its answer availability and factual agreement with its own source are
tautological and should be interpreted as retrieval rather than model performance.

\begin{table}[t]
\centering
\caption{Tiered traceability on the same 45 operational questions.}
\label{tab:traceability}
\footnotesize
\setlength{\tabcolsep}{4pt}
\renewcommand{\arraystretch}{1.08}
\begin{tabularx}{\linewidth}{@{}Xcc@{}}
\toprule
\textbf{Metric} &
\textbf{KG retrieval} &
\textbf{Claude Sonnet 4.6} \\
\midrule
Row-level citation / locator &
45/45 &
0/45 \\

Portal-level URL &
45/45 &
27/45 \\

Specific answer returned &
45/45 &
29/45 \\

PHI answered &
15/15 &
6/15 \\

MSP answered &
15/15 &
13/15 \\

CGWB exact block count &
15/15 &
0/15 \\

Resolvable today via direct URL or locator &
45/45 &
0/45 \\
\bottomrule
\end{tabularx}
\end{table}

The strongest difference appears at \emph{row-level traceability}. Claude provided a
government portal or homepage in 27/45 cases, showing that the comparison is not
simply ``cited'' versus ``uncited.'' However, none of the 45 responses contained a
record-level locator sufficient to recover the exact supporting row. KG retrieval
returned such a locator for all 45 cases. Thirty remained directly reachable at their
stored URL and 15 PHI cases remained recoverable through the stored RC identifier after
the original page drifted.

Claude also behaved responsibly in several cases by declining rather than fabricating
an answer. It answered 29/45 questions overall, including 6/15 PHI and 13/15 MSP
questions. Among the 13 MSP questions it attempted, 10 were within the evaluation
tolerance of $\pm$ Rs.~200/qtl (77\%)
. On groundwater questions, it sometimes recovered
the correct qualitative condition but did not provide the exact block-level counts.
These observations reinforce that this experiment measures evidence traceability rather
than demonstrating that structured retrieval universally outperforms an LLM.

\paragraph{Perplexity comparison.}
We compared Perplexity responses with read-only Neo4j query results for 25 questions, five each for Chittoor, Pune, Solapur, Nashik, and Nagpur. One response matched the KG on every requested field, six were partial matches, three disagreed, and 15 were unanswered or incomplete. Twenty responses included a URL. On all ten questions about market prices on 20 August 2026, Perplexity linked to Agmarknet but supplied none of the requested minimum, median, or maximum prices. The KG returned values for all 25 questions, although none of these outputs included a record locator. We scored agreement against the stored KG values without independently verifying their factual accuracy.

\subsubsection{E4: Cross-Domain Composition Through Location Anchoring}

Finally, we test whether the LGD district anchor serves as a usable join key across
independently published public datasets. We materialize cross-domain profiles for three
districts selected to span contrasting agroclimatic settings:
\textbf{Thanjavur} (Tamil Nadu), \textbf{Bikaner} (Rajasthan), and
\textbf{Golaghat} (Assam). Each profile combines information from seven government
sources across crops, soil, climate, groundwater, market/MSP information, pesticide
PHI, fertilizer recommendations, and KVK extension information.

\begin{table}[t]
\centering
\caption{Illustrative cross-domain profiles produced through a shared district identifier.}
\label{tab:district-showcase}
\footnotesize
\setlength{\tabcolsep}{3pt}
\renewcommand{\arraystretch}{1.08}
\begin{tabularx}{\linewidth}{@{}p{1.6cm}X X X@{}}
\toprule
\textbf{Dimension} &
\textbf{Thanjavur} &
\textbf{Bikaner} &
\textbf{Golaghat} \\
\midrule
Agroclimate &
Irrigated delta &
Hyper-arid &
High-rainfall NE \\

Groundwater &
0/9 safe taluks &
3/8 safe blocks &
8/8 safe blocks \\

Problem soil &
Saline &
Saline / sandy &
Acidic \\

Market vs.\ MSP &
Rice: +Rs.~1,059 &
-- &
Maize: --Rs.~210 \\

Example PHI &
36 days &
40 days &
36 days \\

Sources joined &
7 &
7 &
7 \\
\bottomrule
\end{tabularx}
\end{table}

The value of the join is not merely that several attributes appear on one card.
Independent sources can reveal relationships that no single portal exposes.
In Thanjavur, the crop profile associated with an irrigated rice-growing delta is
qualified by a groundwater assessment showing no safe taluks in the evaluated table.
In Bikaner, groundwater stress and saline/sandy soils jointly expose two independent constraints on irrigation expansion. In Golaghat, groundwater conditions are favorable while the observed maize market price is Rs.210/qtl below the corresponding MSP.
These observations emerge only when independent government records are joined through
the same district identifier.

The composition mechanism is general, but current coverage is not uniform:
740 of 784 districts have sufficiently dense multi-domain profiles, while 44 districts
remain thin or incomplete. The three districts above are therefore demonstrations of
the join mechanism rather than evidence that every district currently has equivalent
coverage.

\subsection{What the Evaluation Establishes}

Table~\ref{tab:eval-summary} summarizes the relationship between the paper's main
claims and their empirical support.

\begin{table}[t]
\centering
\caption{Summary of claims, evaluations, and observed results.}
\label{tab:eval-summary}
\footnotesize
\setlength{\tabcolsep}{4pt}
\renewcommand{\arraystretch}{1.08}
\begin{tabularx}{\linewidth}{@{}p{0.7cm}X X@{}}
\toprule
\textbf{Eval.} & \textbf{Claim tested} & \textbf{Observed result} \\
\midrule
E1 &
Provenance is enforced during construction &
0 unsourced factual relations; 31.5\% explicit edge-level provenance \\

E2 &
Stored evidence remains auditable &
15/20 URLs directly live; 14/15 sampled claims cleanly verified \\

E3 & Record locators returned on 45 KG-derived questions
   & KG retrieval returned a row-level locator in 45/45 cases and Claude in 0/45 cases. \\
   

E4 &
Location anchoring enables cross-domain composition &
Seven public sources joined in each of three contrasting district demonstrations \\
\bottomrule
\end{tabularx}
\end{table}

These evaluations support a \emph{graded} claim of citizen-auditability rather than
an absolute claim of truth. The graph contains no completely unsourced factual
relations under the current audit, but only 31.5\% currently store provenance explicitly
at the relation level and only 2.6\% satisfy the strongest edge-level
URL-plus-access-date criterion. Direct source URLs also drift over time, although stored
locators preserve recoverability in the evaluated cases. Finally, the head-to-head study
tests traceability rather than general answer quality, and the cross-domain demonstration
covers three districts rather than all possible district profiles.

\end{document}